\documentclass[conference]{IEEEtran}
\usepackage{times}
\usepackage[numbers]{natbib}
\usepackage{multicol}
\usepackage{amsmath,amssymb,graphicx,booktabs,tabularx,placeins,xcolor}
\usepackage[bookmarks=true,hidelinks]{hyperref}
\hypersetup{pdfauthor={Xuanwei An, Dezhong Chen, Xiaowei Zhou, Junyu Dong},pdftitle={HistGeo-SLAM: Reliable Historical Geometry Fusion for Underwater Gaussian Splatting SLAM},pdfsubject={Underwater Gaussian Splatting SLAM}}
\newcommand{\OmegaModel}{VGGT-\ensuremath{\Omega}}
\newcommand{\Simthree}{\ensuremath{\mathrm{Sim}(3)}}
\newcommand{\PSNR}{PSNR\(\uparrow\)}
\newcommand{\SSIM}{SSIM\(\uparrow\)}
\newcommand{\LPIPS}{LPIPS\(\downarrow\)}
\newcommand{\ATE}{ATE\(\downarrow\)}

\newcommand{\MetricHead}{\PSNR&\SSIM&\LPIPS}

\newcommand{\figref}[1]{Fig.~\ref{#1}}
\newcommand{\tabref}[1]{Table~\ref{#1}}

\newenvironment{widetablecols}[2][2.4pt]
  {\footnotesize\setlength{\tabcolsep}{#1}\tabular{@{}#2@{}}}
  {\endtabular}

\makeatletter
\newenvironment{experimentpanel}[1]
  {\par\noindent\begin{minipage}{\linewidth}\def\@captype{#1}}
  {\end{minipage}\par}
\makeatother
\title{HistGeo-SLAM: Reliable Historical Geometry Fusion for Underwater Gaussian Splatting SLAM}
\author{%
  \IEEEauthorblockN{%
    \href{https://openreview.net/profile?id=~AnXuanwei2}{Xuanwei An}\textsuperscript{1},\quad
    \href{https://openreview.net/profile?id=~Dezhong_Chen3}{Dezhong Chen}\textsuperscript{1},\quad
    \href{https://openreview.net/profile?id=~Xiaowei_Zhou2}{Xiaowei Zhou}\textsuperscript{1},\quad
    \href{https://openreview.net/profile?id=~Junyu_Dong1}{Junyu Dong}\textsuperscript{1}}
  \IEEEauthorblockA{\textsuperscript{1}Ocean University of China (ouc.edu.cn) -- CN}}
\renewcommand{\IEEEkeywordsname}{Keywords}
\begin{document}
\maketitle
\thispagestyle{empty}
\pagestyle{empty}
\begin{abstract}
Underwater scattering, attenuation, weak texture, and limited visibility make cross-view depth estimation unreliable, even when incremental tracking remains feasible. In Gaussian SLAM, inconsistent depths can leave gaps or duplicate surfaces. We present HistGeo-SLAM, a monocular underwater Gaussian splatting SLAM system that decouples pose updates from historical geometry fusion. An underwater-adapted MASt3R front end maintains camera poses and local depth, while a covisibility memory retrieves earlier keyframes for multi-view depth inference with an adapted \OmegaModel{} model. The mapper aligns multi-view depth to the tracker scale and admits it only when confidence, cross-model depth agreement, and historical reprojection checks pass; rejected pixels retain valid front-end depth. Verified non-water depth initializes Gaussians, and a calibrated frozen-depth prior regularizes rendered depth and relative surface ordering. On four SeaThru-NeRF scenes and common valid MIMIR-UW targets, HistGeo-SLAM achieves the best performance compared with the baselines.
\end{abstract}
\begin{IEEEkeywords}
Underwater SLAM; 3D Gaussian splatting; marine robots; multi-view geometry
\end{IEEEkeywords}
\IEEEpeerreviewmaketitle

\section{Introduction}
An underwater robot surveying a reef must continuously locate and build a map that can be used on a later pass. Scattering and attenuation change the appearance of the same surface with viewing distance, while weak texture and limited visibility narrow the region over which the robot can establish correspondences~\citep{seathru}. Incremental two-view tracking can continue as long as successive images share enough structure~\citep{watersplat,mast3rslam}. However, a small mapping window can yield inconsistent depths for the same surface across viewpoints, even when tracking succeeds. Since depth determines where Gaussians are inserted, these discrepancies can leave gaps or duplicate surfaces.

Earlier keyframes can reveal partially visible surfaces or provide another viewing direction. A memory organized by covisibility can retrieve these frames even when they lie outside the most recent window.
Recent multi-view models can estimate depth and camera poses jointly from such overlapping images~\citep{vggtomega}. Prior SLAM work uses these predictions to register submaps through pose and scale optimization~\citep{unisim}. For a robot returning to a mapped reef, the trajectory already provides an estimate of where the earlier observation was taken. The remaining question is whether the depth inferred from both visits belongs at the proposed location in the map. A difference in scale can shift an entire depth window, while viewpoint changes can make the same map point visible in one frame and occluded in another.

\begin{figure*}[t]
\centering
\includegraphics[width=.88\textwidth]{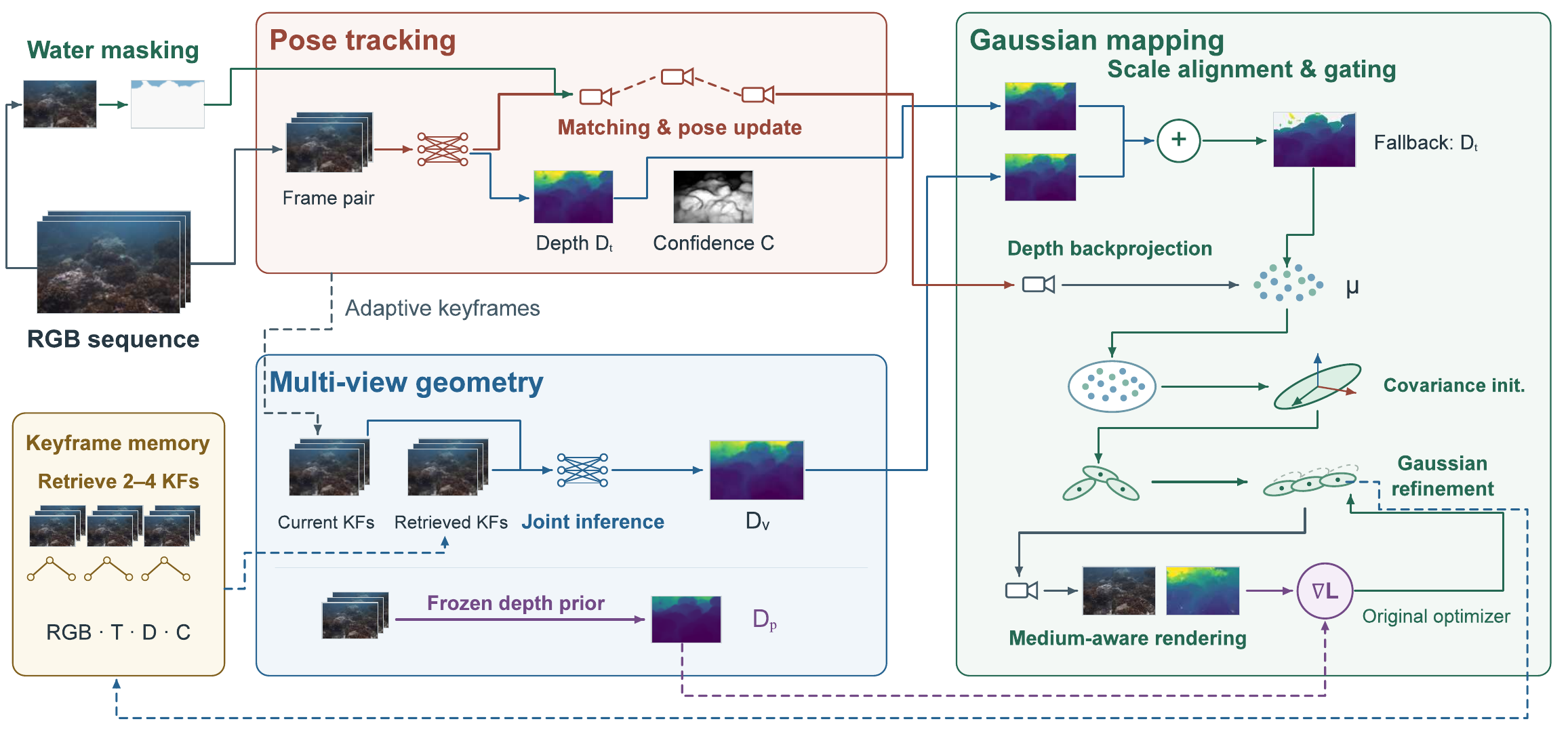}
\caption{HistGeo-SLAM overview. The two-view front end tracks and updates camera poses. The multi-view branch reads current and historical keyframes. Fused depth enters Gaussian mapping through back-projection and covariance initialization, and the frozen depth prior provides map supervision.}
\label{fig:system}
\end{figure*}

To address these challenges, we propose HistGeo-SLAM, a monocular underwater Gaussian SLAM system that separates pose updates from historical geometry fusion (\figref{fig:system}). An underwater-adapted MASt3R front end maintains camera poses and local depth, while a covisibility memory retrieves earlier keyframes for joint multi-view depth inference with an adapted \OmegaModel{} model. Rather than blindly accepting multi-view depth or overwriting tracker poses, the mapper aligns it to the front-end scale and admits fused estimates only where confidence, cross-model agreement, and historical reprojection checks pass. Outside open water, this depth initializes Gaussians, and a calibrated frozen depth prior regularizes mapping. We evaluate reconstruction on SeaThru-NeRF~\citep{seathrunerf} and privately collected underwater sequences, and assess depth and reprojection errors on MIMIR-UW~\citep{mimir}.

Our main contributions are as follows. 
\begin{itemize}
    \item We separately fine-tune all parameters of MASt3R and \OmegaModel{} on mixed real and synthetic underwater data. MASt3R learns local geometry and cross-view correspondences for tracking, while \OmegaModel{} provides multi-view depth for mapping. 
    \item We retrieve historical keyframes by covisibility and viewing direction, align multi-view depth to the tracker scale, and fuse pixels supported by confidence, depth agreement, and reprojection. 
    \item We use water masks and local covariance to initialize Gaussians from the selected depths. A calibrated, frozen depth prior then constrains rendered depth and surface ordering during mapping.
\end{itemize}

\setcounter{dbltopnumber}{1}

\section{Related Work}
\textbf{Implicit mapping.} GO-SLAM~\citep{goslam} couples global pose optimization with an implicit surface representation. GlORIE-SLAM~\citep{glorie} uses a neural point cloud and jointly refines disparities, scales, and poses to maintain consistency between the trajectory and the map.

\textbf{Gaussian mapping.} MonoGS~\citep{monogs} uses a shared Gaussian map for tracking and mapping. HI-SLAM2~\citep{hislam} incorporates monocular depth priors into dense tracking and updates local Gaussians when keyframe poses change. OpenGS-SLAM~\citep{opengs} estimates outdoor camera motion from regressed pointmaps and jointly optimizes poses and Gaussians. S3PO-GS~\citep{s3po} uses a scale-consistent Gaussian pointmap to constrain outdoor tracking and mapping.

\textbf{Underwater SLAM and multi-view geometry.} WaterSplat-SLAM~\citep{watersplat} combines incremental two-view tracking, open-water filtering, and medium-aware Gaussian mapping~\citep{gs}. A multi-view geometry model~\citep{vggtomega} can infer depth jointly from overlapping views, and prior work~\citep{unisim} uses such predictions to register submaps through joint pose and scale optimization. In HistGeo-SLAM, the front end remains responsible for pose updates. Verified depth from retrieved historical observations supports Gaussian initialization and regularization on the front-end scale.

\section{Method}
\subsection{System Overview}
The overview of the proposed method is shown in \figref{fig:system}. MASt3R maintains the trajectory. The mapper uses those poses both to retrieve earlier views of the current surface and to reproject candidate depths into those views. \OmegaModel{} estimates depth jointly from current and retrieved images. The mapper aligns this depth to the MASt3R scale and fuses it with local depth where the geometric checks pass. Outside open water, the resulting depth initializes Gaussians. A frozen depth prior then constrains their optimization at the front-end poses.

\subsection{Pose Writing and Historical Geometry Reading}
\label{sec:history}
The tracking front end supplies the camera poses used for both retrieval and mapping. MASt3R~\citep{mast3r} matches each incoming image to the current keyframe. Its local pointmaps supply 3D coordinates, its descriptors establish correspondences, and its confidence estimates weight the matches used for tracking and adaptive keyframing~\citep{mast3rslam,watersplat}. When either match endpoint lies in open water, optional weighting reduces its confidence from \(m\) to \((1-w_{\mathrm{water}})m\), where \(w_{\mathrm{water}}\) is the water penalty.

The memory supplies additional views of surfaces visible in the current window. We store keyframe images, poses, depths, and confidences~\citep{unisim}. To measure covisibility, we project stored 3D samples into the current camera and count those that fall inside the image and agree with its depth. For historical frame \(h\) and eligible current frame \(c\), we compute
\begin{equation}
q(h,c)=\frac{o_{hc}\cos\theta_{hc}}
{1+\lVert\mathbf t_h-\mathbf t_c\rVert/\max(\zeta_h,\varepsilon_z)}.
\label{eq:retrieval}
\end{equation}
Here \(o_{hc}\) measures covisibility, \(\theta_{hc}\) the optical-axis angle, and \(\mathbf t\) camera translation. The historical depth \(\zeta_h\), floored at \(\varepsilon_z\), normalizes displacement. We exclude frames already in the current window. For each historical candidate we take its highest score over current views that pass the covisible match-count and relative depth checks. Candidates with no eligible pair are discarded. The cosine favors similar viewing directions, and normalizing translation by scene depth makes a given baseline count less for a distant surface. If too few qualify, inference uses the current window alone. \OmegaModel{} jointly processes the selected RGB images. Only its depths for current views enter mapping.

\subsection{Scale Alignment, Reliability Gating, and Depth Fusion}
\label{sec:fusion}
\begin{figure*}[t]
\centering
\includegraphics[width=.82\textwidth]{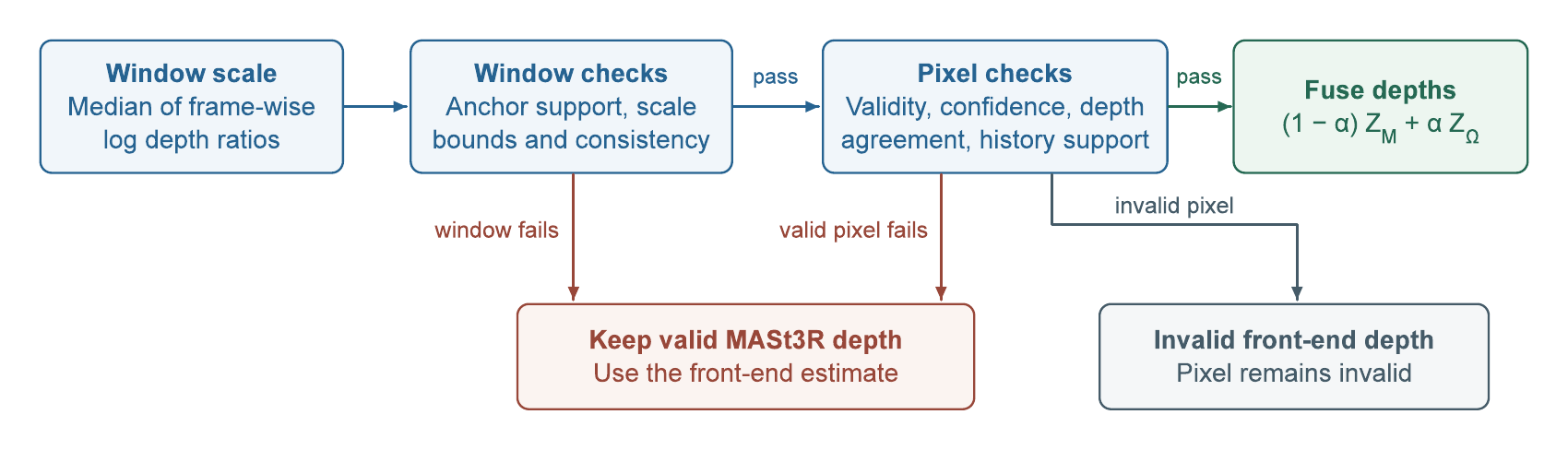}
\caption{Admission of historical depth into the map. After window-level scale alignment, valid pixels are checked for confidence, depth agreement, and reprojection support when historical views are available. Pixels passing both gates use fused depth. Other valid pixels retain the front-end depth, and invalid front-end pixels remain invalid.}
\label{fig:depth-gate}
\end{figure*}
Fusion determines which pixels can use multi-view depth and which retain the tracker estimate (\figref{fig:depth-gate}).

\textbf{Scale alignment.} A window-wide scale shift can mimic disagreement about a surface. We first compare log depths at pixels \(p\) with valid predictions from both models in frame \(i\).
\begin{equation}
\rho_{i,p}=\log D_{\mathrm M,i,p}-\log D_{\Omega,i,p}.
\label{eq:log-depth-ratio}
\end{equation}
\(D_{\mathrm M}\) and \(D_\Omega\) are the depths predicted by the two-view front end and the multi-view model, respectively. After rejecting outlying ratios, we take the within-frame median over the remaining anchors \(\mathcal T_i\).
\begin{equation}
\ell_i=\operatorname*{median}_{p\in\mathcal T_i}\rho_{i,p}.
\label{eq:align-a}
\end{equation}
\(\ell_i\) estimates the log scale offset of frame \(i\). Taking the median across frames and exponentiating gives the window scale.
\begin{equation}
\sigma=\exp\!\bigl(\operatorname*{median}_i\ell_i\bigr).
\label{eq:window-scale}
\end{equation}
Rescaling puts both depths in front-end units.
\begin{equation}
\widetilde D_\Omega=\sigma D_\Omega .
\label{eq:align-b}
\end{equation}

\textbf{Reliability gate.} As shown in \figref{fig:depth-gate}, if anchors are insufficient or scales are out of bounds or inconsistent across frames, the window retains the front-end depth. For a window that passes these tests, we compute the relative discrepancy at valid pixels.
\begin{equation}
e_p=\frac{\lvert\widetilde D_{\Omega,p}-D_{\mathrm M,p}\rvert}
           {D_{\mathrm M,p}} .
\label{eq:depth-discrepancy}
\end{equation}
The discrepancy \(e_p\) tests local depth agreement after scale alignment. We admit multi-view depth at pixel \(p\) when
\begin{equation}
G_p=\operatorname{valid}(p)\wedge(C_{\Omega,p}\ge\tau_c)
       \wedge(e_p\le\tau_d)\wedge H_p .
\label{eq:gate}
\end{equation}
Here \(C_{\Omega,p}\) is the multi-view confidence and \(\tau_c\) is its floor and \(\tau_d\) the discrepancy limit. With history available, \(H_p\) compares the candidate's projected axial depth with the stored depths in the retrieved cameras. Agreement across historical views supports the candidate. A stored surface substantially behind the candidate conflicts with its proposed position along that ray. Failed checks preserve valid front-end depth. Invalid pixels remain invalid.

\textbf{Reference blend.} At accepted pixels, \(Z_{\mathrm M}\) denotes the local depth and \(Z_\Omega\) the scale-aligned multi-view depth. Their fixed-weight blend is
\begin{equation}
Z_{\mathrm{ref}}=(1-\alpha)Z_{\mathrm M}+\alpha Z_\Omega .
\label{eq:reference-depth}
\end{equation}
The multi-view weight \(\alpha\) is fixed across pixels.

\subsection{Water Masking and Gaussian Initialization from Fused Depth}
This module converts the selected depth into Gaussian centers, orientations, and scales. We obtain the open-water mask from the RGB-only path of a segmentation model~\citep{geocue} trained on SUIM~\citep{suim}. Pixels labeled as open water do not seed Gaussians. We back-project each remaining valid pixel and transform it to world coordinates with the tracker pose. Its 3D position sets the Gaussian center. To align the initial axes with the local surface, we compute the covariance~\citep{gsicp} of its neighborhood \(\mathcal N\).
\begin{equation}
\boldsymbol\Sigma=
\operatorname*{mean}_{j\in\mathcal N}
\bigl[(\mathbf x_j-\boldsymbol\mu)(\mathbf x_j-\boldsymbol\mu)^\top\bigr].
\label{eq:local-covariance}
\end{equation}
\(\mathbf x_j\) is a neighboring point and \(\boldsymbol\mu\) is the mean of the \(\kappa\) nearest points. We eigendecompose \(\boldsymbol\Sigma\).
\begin{equation}
\boldsymbol\Sigma=\mathbf R\boldsymbol\Lambda\mathbf R^\top .
\label{eq:covariance-axes}
\end{equation}
\(\mathbf R\) gives the Gaussian axes and the diagonal entries of \(\boldsymbol\Lambda\) are the corresponding eigenvalues. We take their square roots and normalize by the initialization depth \(z\).
\begin{equation}
\mathbf s_{\mathrm{init}}=
\frac{\sqrt{\operatorname{diag}(\boldsymbol\Lambda)}}
     {\max(\lambda z^\pi,\varepsilon_{\mathrm s})}.
\label{eq:cov}
\end{equation}
\(\lambda\) scales the depth normalization, \(\pi\) is its exponent, and \(\varepsilon_{\mathrm s}\) bounds the denominator from below. Numerical clipping, color, opacity, and medium-aware mapping follow the existing pipeline.

\begin{figure*}[!t]
\input{tables/comparison.tex}
\vspace{4pt}
\input{tables/private_clips.tex}
\vspace{4pt}
\begin{experimentpanel}{figure}
\centering
\includegraphics[width=.90\linewidth]{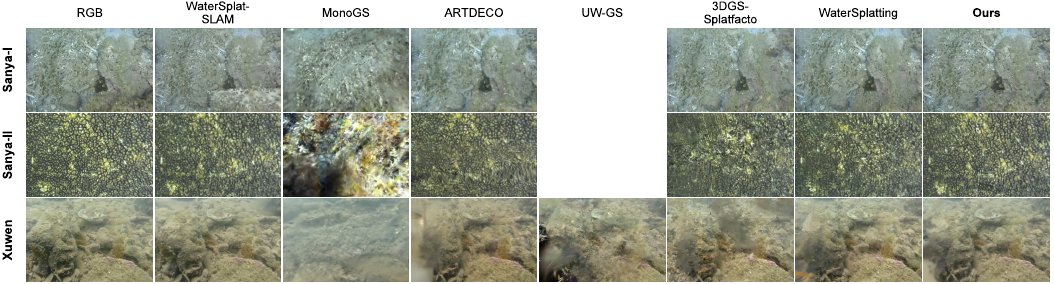}
\caption{Matched-view reconstructions on private clips. Each scene shows a non-keyframe held out from map training by every method shown. Blank cells indicate unavailable renders.}
\label{fig:private-clips}
\end{experimentpanel}
\end{figure*}

\subsection{Frozen-Depth Geometric Regularization}
The regularizer keeps multi-view geometry active after initialization. At the tracker poses, it penalizes departures from a calibrated depth target and reversals in the front-to-back ordering of surfaces.

\textbf{Anchor alignment.} We calibrate a frozen multi-view depth prior~\citep{vggs} to the rendered map. Reprojection, depth agreement, texture, water masks, and visibility define the anchors \(\mathcal A\) for the affine fit.
\begin{equation}
\begin{split}
(\xi,\upsilon)&=\arg\min_{a,b}\ 
       \operatorname*{mean}_{p\in\mathcal A}
       \bigl[aD_{\Omega,p}+b-\operatorname{sg}(D_{\mathrm r,p})\bigr]^2 .
\end{split}
\label{eq:anchor-fit}
\end{equation}
\(D_{\Omega,p}\) is the \(\Omega\) prior, \(D_{\mathrm r,p}\) is rendered depth, and \(\operatorname{sg}\) stops gradients. The fit estimates scale \(\xi\) and offset \(\upsilon\). We retain positive-scale fits to obtain aligned depth.
\begin{equation}
D_{\mathrm a,p}=\xi D_{\Omega,p}+\upsilon .
\label{eq:anchors}
\end{equation}

\textbf{Frozen target.} For supervised pixels \(p\in\mathcal V\), we use rendered depth in the reliable region \(\mathcal R\). Elsewhere, we add a frame-wide offset \(\delta_\tau\) to the aligned prior. At calibration step \(\tau\), this offset averages the signed residuals (rendered minus aligned depth) over the anchors with the smallest absolute fit errors. A pixel is reliable if its absolute fit error is at most the largest absolute anchor error.
\begin{equation}
D^{(\tau)}_{\mathrm t,p}=
\begin{cases}
\operatorname{sg}(D^{(\tau)}_{\mathrm r,p}), & p\in\mathcal R,\\
\operatorname{sg}(D^{(\tau)}_{\mathrm a,p}+\delta_\tau), & p\in\mathcal V\setminus\mathcal R .
\end{cases}
\label{eq:frozen-depth-target}
\end{equation}
We cache the detached target at step \(\tau\). At each subsequent mapping step \(t\), the renderer evaluates the current Gaussians from the same camera. The depth loss averages the absolute difference from the cached target over supervised pixels. Keeping the target fixed between calibrations prevents it from moving with each map update.
\begin{equation}
\mathcal L_{\mathrm d}=
\operatorname*{mean}_{p\in\mathcal V}\lvert D^{(t)}_{\mathrm r,p}-D^{(\tau)}_{\mathrm t,p}\rvert .
\label{eq:depth-loss}
\end{equation}

\textbf{Relative ordering.} For an eligible pixel pair \((p,q)\), let \(\Delta_\Omega=D_{\Omega,p}-D_{\Omega,q}\) be the prior depth difference and \(\Delta_{\mathrm r}=D_{\mathrm r,p}-D_{\mathrm r,q}\) the rendered difference. The pairwise loss is
\begin{equation}
\ell(p,q)=\operatorname{ReLU}\!\bigl(\mu-\operatorname{sign}(\Delta_\Omega)\Delta_{\mathrm r}\bigr).
\label{eq:pairwise-ranking}
\end{equation}
\(\mu\) is the ranking margin. The loss increases when the rendered order reverses the prior or its separation is too small. We group eligible pairs by local offset or cross-region sampling and average the group losses.
\begin{equation}
\mathcal L_{\mathrm r}=
\operatorname*{mean}_{g\in\mathcal G}\ 
\operatorname*{mean}_{(p,q)\in g}\ell(p,q).
\label{eq:ranking-loss}
\end{equation}
\(\mathcal G\) contains the groups of eligible pairs. Each offset group contributes equally after averaging over its pairs.

\textbf{Mapping objective.} We augment the medium-aware mapping loss \(\mathcal L_{\mathrm{WS}}\)~\citep{watersplat} with the mean absolute depth error and pairwise margin ranking loss. The first term uses depths calibrated at reliable anchors. The second uses the relative order predicted for pixel pairs. Gradients from both pass through rendered depth to the Gaussian parameters.
\begin{equation}
\mathcal L=\mathcal L_{\mathrm{WS}}+
\omega(t)\bigl(\lambda_{\mathrm d}\mathcal L_{\mathrm d}
             +\lambda_{\mathrm r}\mathcal L_{\mathrm r}\bigr).
\label{eq:posterior}
\end{equation}
\(\lambda_{\mathrm d}\) and \(\lambda_{\mathrm r}\) weight the depth and ranking terms, respectively. Both are inactive during warm-up. Subsequently \(\omega(t)\) increases their contribution to the existing Gaussian optimizer. We skip the regularizer whenever too few anchors are available or the affine fit degenerates.

\subsection{Underwater Adaptation}
\label{sec:training}
Underwater adaptation trains local descriptors for tracking and multi-view geometry for mapping. We separately fine-tune all parameters of MASt3R~\citep{mast3r} and \OmegaModel{}~\citep{vggtomega} from pretrained or previously adapted weights using two-GPU distributed mixed-precision training. We mix TartanAir-Ocean~\citep{tartanocean}, UWStereo~\citep{uwstereo}, Sweet-corals~\citep{sweetcorals}, FLSea~\citep{flsea}, and additional privately collected underwater sequences from Sanya. The private sequences used for fine-tuning are entirely disjoint from those used for evaluation. Synthetic images provide depth and geometry labels. For real images we use the available camera calibration and geometry annotations. For Sweet-corals, sparse 3D points and cross-view correspondences reconstructed using COLMAP~\citep{colmap} provide pseudo-labels. We monitor held-out validation data and freeze both networks during SLAM.

MASt3R combines confidence-weighted 3D point regression with a contrastive descriptor loss on valid cross-view correspondences~\citep{infonce}. The first term supervises the pointmaps used for local geometry. The second trains descriptors to associate observations of the same point across images.
\begin{equation}
\mathcal L_{\mathrm M}=
\mathcal L_{\mathrm{conf}}+
\lambda_{\mathrm{match}}\mathcal L_{\mathrm{match}} .
\end{equation}
For \OmegaModel{}, the camera, depth, pointmap, and cross-view consistency losses jointly supervise the geometry of a window. Camera predictions receive supervision during training even though only depth and confidence from this branch enter the running mapper.
\begin{equation}
\begin{aligned}
\mathcal L_\Omega={}&\lambda_{\mathrm{cam}}\mathcal L_{\mathrm{cam}}
+\lambda_{\mathrm{dep}}\mathcal L_{\mathrm{dep}}\\
&+\lambda_{\mathrm{pts}}\mathcal L_{\mathrm{pts}}
+\lambda_{\mathrm{con}}\mathcal L_{\mathrm{con}} .
\end{aligned}
\end{equation}
Each loss term uses only samples with the corresponding supervision.

\section{Experiments}
\label{sec:experiments}
\subsection{Protocol and Main Results}
We evaluate on Curasao, RedSea, JapRedSea, and Panama from SeaThru-NeRF~\citep{seathrunerf}. We score successfully rendered non-keyframes after adaptive keyframing. After mapping, we follow the existing post-processing pipeline~\citep{watersplat}, whose parameters can be set manually. We use fixed depth weights and report scene-averaged PSNR, SSIM~\citep{ssim}, LPIPS~\citep{lpips}, and \Simthree{}-aligned trajectory metrics.

With up to four current and four historical frames, HistGeo-SLAM averages \(26.84\)~dB PSNR, \(0.824\) SSIM, and \(0.205\) LPIPS, improving all three reported four-scene averages over WaterSplat-SLAM and ARTDECO (\tabref{tab:published}). Adaptive selection can yield different test views, and published scores retain their original protocols.

\subsection{Reconstruction on Private Sequences}
Across selected clips from Sanya-I, Sanya-II, and Xuwen, HistGeo-SLAM outperforms WaterSplat-SLAM, WaterSplatting, and ARTDECO on all three scene-averaged reconstruction metrics (\tabref{tab:private-clips}). \figref{fig:private-clips} shows reference images and renders of the same views.

\subsection{Ablation on SeaThru-NeRF}
\tabref{tab:ablation} compares original WaterSplat-SLAM, underwater-fine-tuned MASt3R with the same mapping backend, and full HistGeo-SLAM. The full system adds historical multi-view depth fusion, water segmentation, and frozen-depth regularization. Adaptive keyframing yields different test views across settings, so this table compares the full configurations.

\vspace{4pt}
\begin{experimentpanel}{table}
\centering
\caption{Three-variant ablation on the four SeaThru-NeRF scenes.}
\label{tab:ablation}
\begin{widetablecols}[3.5pt]{lrrrr}
\toprule
 Configuration & \MetricHead & \ATE \\
\midrule
 Original & 24.92 & 0.754 & 0.296 & 0.325 \\
Underwater-fine-tuned MASt3R & \underline{26.44} & \underline{0.816} & \underline{0.239} & \textbf{0.117} \\
\textbf{Full HistGeo-SLAM} & \textbf{26.84} & \textbf{0.824} & \textbf{0.205} & \underline{0.119} \\
\bottomrule
\end{widetablecols}
\par\smallskip{\footnotesize All settings use adaptive keyframing. Metrics are equal-scene averages. ATE is Sim(3)-aligned and expressed in reference-trajectory units.}
\end{experimentpanel}

\vspace{4pt}

\subsection{Depth and Reprojection Errors on Common Targets}
We separately evaluate depth and reprojection errors on MIMIR-UW~\citep{mimir}. Of \(48\) targets from two tracks, \(19\) pass the validity checks for all configurations. Adding historical views to the current window lowers reprojection AbsRel from 0.526 to 0.319, while depth AbsRel rises from 0.148 to 0.158. This comparison probes cross-view consistency of the depth predictions. The full method has the lowest depth and reprojection errors on this common subset (\tabref{tab:depth}).

\begin{experimentpanel}{table}
\centering
\caption{MIMIR-UW SeaFloor Algae depth errors. We attempted 48 targets across two tracks and score the 19 valid for all methods.}
\label{tab:depth}
\begin{widetablecols}[2pt]{lccccc}
\toprule
 Setting & Valid & \multicolumn{2}{c}{Depth} & \multicolumn{2}{c}{Reprojection} \\
\cmidrule(lr){3-4}\cmidrule(lr){5-6}
& & AbsRel$\downarrow$ & RMSE$\downarrow$ & AbsRel$\downarrow$ & RMSE$\downarrow$ \\
\midrule
 Adapted MASt3R & 21/48 & 0.258 & 1269.679 & 0.691 & 21.008 \\
\OmegaModel{} current views & 21/48 & 0.148 & 2.106 & 0.526 & 9.460 \\
Ours & 19/48 & \textbf{0.131} & \textbf{1.233} & \textbf{0.262} & \textbf{1.407} \\
\bottomrule
\end{widetablecols}
\par\smallskip{\footnotesize Valid counts are method-specific. RMSE is reported in m.}
\end{experimentpanel}

\section{Limitations and Conclusion}
HistGeo-SLAM reuses earlier views of a surface while keeping the trajectory in the tracking front end. The complete system improves mean held-out rendering quality over WaterSplat-SLAM on the four SeaThru-NeRF scenes and the private clips. Historical depth is available only where the camera revisits a surface with sufficient overlap. Where visibility or tracking limits reprojection support, the mapper retains the local depth.

\FloatBarrier
\clearpage
\bibliographystyle{plainnat}
\bibliography{references}
\end{document}